\documentclass[cameraready]{Interspeech}
\title{Beyond Standard Greek: Adapting Whisper for Greek Dialects through Curriculum Multitask Learning}

\author[affiliation={1}]{Antigoni}{Klimi}
\author[affiliation={1}]{Dimitrios}{Damianos}
\author[affiliation={1,2}]{Stavros}{Bompolas}
\author[affiliation={1,2}]{Vivian}{Stamou}
\author[affiliation={1,2}]{Stella}{ Markantonatou}
\author[affiliation={1}]{Vassilis}{Katsouros}
\author[affiliation={1}]{Georgios}{Paraskevopoulos}

\address{
$^1$ Institute for Language and Speech Processing (ILSP), Athena Research Center, Greece \\
$^2$ Archimedes Unit, Athena Research Center, Greece
}

\email{
 \{antigoni.klimi, d.damianos, s.bompolas, vistamou, marks, vsk, g.paraskevopoulos\}@athenarc.gr\\}


\usepackage{comment}
\usepackage{multirow}

\newcommand\mfootnotesize[1]{\mbox{\footnotesize\ensuremath{#1}}}

\begin{document}

\maketitle

\begin{abstract}
In this work, we investigate training strategies for improved Whisper adaptation for Greek dialects under low-resource constraints. We propose a unified framework that integrates three pillars: data augmentation with an adjacent donor language, multitask learning (joint speech recognition and translation), and a staged curriculum.
Our curriculum is implemented as a progressive training pipeline, beginning with cross-lingual translation and donor-language supervision, gradually transitioning to dialect-specific ASR.
Empirical results across three distinct low-resource settings (Cypriot, Cretan, and Messenian) demonstrate that our method consistently outperforms conventional fine-tuning across various model scales. Furthermore, detailed ablations validate our design choices, confirming that the synergy between curriculum learning and multitask supervision is essential for effective adaptation.

\end{abstract}

\section{Introduction}
\begin{figure*}[t]
    \centering
    \includegraphics[width=0.7\textwidth]{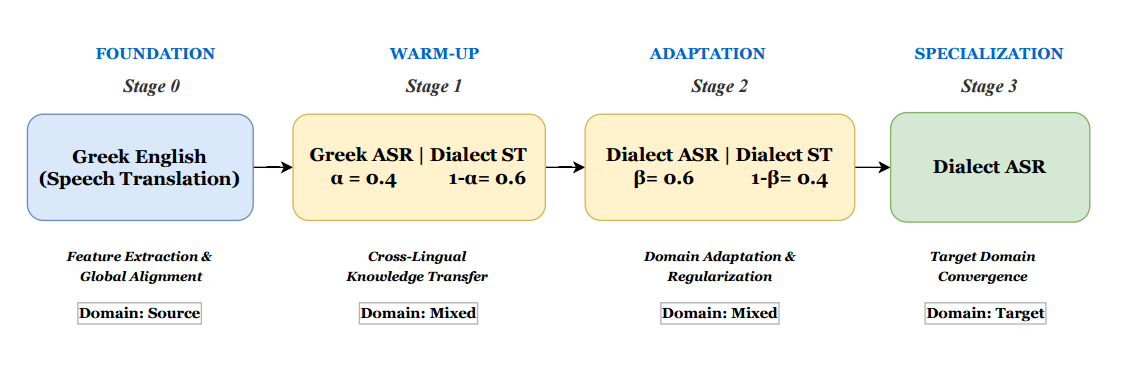}
    \caption{
Staged multitask curriculum for dialectal ASR.
Stage 0 performs Greek speech translation.
Stage 1 mixes Greek ASR ($\alpha$) with dialect-to-English translation ($1-\alpha$).
Stage 2 shifts toward dialect ASR ($\beta$) while retaining translation as regularization ($1-\beta$).
Stage 3 specializes on dialect ASR.}
    \label{fig:curriculum}
    \vspace{-0.2cm}
\end{figure*}

Adapting Automatic Speech Recognition (ASR) systems to regional dialects remains a persistent challenge, even in the era of large-scale self-supervised models. For Greek, Vakirtzian et al.~\cite{vakirtzian2024} and Tsoukala et al.~\cite{tsoukala-et-2026} highlight this gap through a benchmark encompassing a broad range of Greek varieties. Their findings reveal extremely high Word Error Rates (WERs) ($>100$\%) in zero-shot settings, particularly for highly divergent varieties shaped by sustained language contact—such as Aivaliot and Cappadocian under the influence of Turkish, and Griko under the influence of Italo-Romance, as well as Northern Modern Greek varieties (e.g., Lesbian). Even after supervised fine-tuning, a substantial “dialectal tax” remains, with error rates often doubling relative to Standard Modern Greek (SMG), largely due to orthographic variation, dialectal distance, and language-contact effects. This pattern extends beyond Greek. Across more than thirty Indic varieties, Dhasmana et al.~\cite{dhasmana2026dialect} show that phylogenetic proximity to a high-resource language does not guarantee robustness; modest dialect-specific fine-tuning can outperform transfer from related mainstream varieties. Similarly, studies on Scottish English accents~\cite{torgbi-etal-2025-adapting} reveal significant degradation despite large-scale multilingual pretraining, with accent-specific adaptation introducing trade-offs such as contextual bias and overfitting. Together, these findings suggest that dialects constitute distinct acoustic–linguistic domains rather than minor variants of a canonical form.

Under low-resource conditions, various adaptation strategies have been explored. Mansour et al.~\cite{mansour2026doing} combine supervised fine-tuning, pseudo-labeling, and synthetic augmentation for Sudanese Arabic, achieving relative improvements but still trailing standardized benchmarks. The MADASR initiative~\cite{singh2023model} likewise reports persistent gaps across closely related South Asian varieties. Despite advances in self-supervised learning, limited dialectal transcriptions and phonological divergence continue to hinder robustness. Xiao et al.~\cite{xiao2026adapting} further identify a U-shaped adaptability pattern in Whisper, showing that distributing adaptation capacity across layers can reduce errors by up to 29\% in extreme low-resource settings.

Recent work on adapting Whisper to low-resource and domain-mismatched scenarios compares full fine-tuning, selective freezing, and parameter-efficient methods such as Adapters and LoRA~\cite{liu2024exploration}. Results indicate that even fewer than 20 hours of supervision can yield substantial gains, while lightweight modules achieve competitive performance at lower computational cost. Complementary approaches include synthetic data generation for Hindi–English code-mixed speech~\cite{biswas2025whisper} and architectural extensions for streaming ASR via hybrid CTC–attention frameworks~\cite{zhou2025u2whisper}, both demonstrating notable robustness improvements. Multi-task learning~\cite{caruana1997multitask} has also proven effective for dialectal ASR by jointly optimizing transcription with auxiliary objectives. For example, joint dialect identification and ASR improves performance in Telugu~\cite{yadavalli22_interspeech} and Japanese~\cite{imaizumi2022multidialect}, particularly for low-resource dialects. In Greek ASR, Paraskevopoulos et al.~\cite{10.1109/TASLP.2023.3328280} propose Mixed Multi-Domain Self-Supervision (M2DS2), integrating CTC and contrastive objectives to stabilize adaptation, while Damianos et al.~\cite{Damianos2025MSDACP} extend this approach with Multi-Stage Domain Adaptation (MSDA) and Meta Pseudo-Labeling, achieving further gains. Beyond multitask optimization, curriculum learning~\cite{Bengio2009CurriculumL} structures training by example difficulty rather than random sampling. Adaptive curricula that combine signal-based difficulty metrics with student progress signals have achieved up to 33\% relative WER reduction across several low-resource languages~\cite{Kuznetsova2022CurriculumOF}, underscoring the importance of structured training under data scarcity.

In this work, building on recent work on Greek ASR adaptation~\cite{10.1109/TASLP.2023.3328280,Damianos2025MSDACP}, we explore whether curriculum learning principles can be extended to structured cross-task adaptation within Whisper. Although multitask and curriculum learning have each improved ASR, their combination for dialect adaptation remains underexplored: multitask approaches optimize objectives jointly without controlling the adaptation trajectory, while curriculum methods structure data by difficulty but not by supervision type. We propose a staged multitask curriculum for low-resource dialect ASR, introducing a gradual transition from standard-language speech translation, to mixed ASR–translation training, and finally to dialect-specific ASR. This progressive shift in supervision aims to reduce distributional mismatch and stabilize optimization during adaptation. 
Our key contributions are: (a) The proposed curriculum provides state-of-the-art results for Greek dialect adaptation, outperforming current naive fine-tuning approaches, and (b) we present detailed ablation studies indicating that the utilization of the donor language and the joint speech-translation task yield improved adaptation. Our code \footnote{\url{https://github.com/athena-ilsp/Dialect-Adaptation}} and models \footnote{ \url{https://huggingface.co/datasets/ilsp/Dialectal_Adaptation}} are publicly available as open-source resources.



\section{Methodology}

Figure~\ref{fig:curriculum} illustrates our proposed \textit{staged multitask curriculum} for dialectal ASR. 
Our approach extends prior domain adaptation methods by introducing a structured progression across both task and domain dimensions, operating directly at the supervision level to gradually shift training from donor-language translation to dialect-specific ASR. The framework consists of four sequential stages forming a curriculum across (a) task space (translation $\rightarrow$ ASR) and (b) domain space (Standard Greek $\rightarrow$ Dialect).

\subsection{Stage 0: Donor Language Translation}
The initial stage operates exclusively in the source domain and consists entirely of Greek-to-English speech translation (ST) data. 
This foundation phase establishes stable multilingual acoustic–semantic representations under high-resource conditions. By training solely on translation supervision, the model learns  aligned acoustic features before any dialectal variability is introduced.

\subsection{Stage 1: Mixed Domain}

The first transition stage introduces dialectal speech through a mixed-domain sampling strategy. 
Training data are drawn with probability $\alpha$ from the donor language ASR corpus (Standard Greek) and with probability $1-\alpha$ from the Dialect ST corpus. 

Dialectal acoustics are therefore introduced under translation supervision, while source-language transcription remains active. 
This configuration initiates domain shift while maintaining semantically structured supervision, reducing instability that may arise from early dialect-only ASR training.

\subsection{Stage 2: Adaptation}

At this stage, supervision operates entirely within the dialect domain. 
The sampling probability for Dialect ASR is set $\beta$, while Dialect ST samples are drawn with probability $1-\beta$. 
The transition now primarily occurs along the task axis, progressively increasing transcription exposure while retaining partial translation supervision. 
Translation data provide regularizing signals during specialization toward dialectal ASR.

\subsection{Stage 3: Target Domain}

The final stage consists exclusively of Dialect ASR data. 
With both domain and task transitions completed, training converges fully to the target objective, enabling specialization to low-resource dialect transcription.
\subsection{Stage-wise Supervision Schedule}
Let $G_{ST}$ denote Standard Greek-to-English speech translation, $G_{ASR}$ denote Standard Greek ASR, $D_{ST}$ denote Dialect Speech Translation, and $D_{ASR}$ denote Dialect ASR. The stage-dependent dataset $C^{(s)}$, which dictates the data mix at each stage $s$, is constructed as described in Eq.~\eqref{eq:stage-schedule}:


\begin{equation}
\mfootnotesize{
\begin{aligned}
C^{(0)} &= \{\,x \mid x \sim G_{ST}\,\} \\
C^{(1)} &= \{\,x \mid x \sim G_{ASR}\ \text{w.p. }\alpha\ \text{or}\ x \sim D_{ST}\ \text{w.p. }(1-\alpha)\,\} \\
C^{(2)} &= \{\,x \mid x \sim D_{ASR}\ \text{w.p. }\beta\ \text{or}\ x \sim D_{ST}\ \text{w.p. }(1-\beta)\,\} \\
C^{(3)} &= \{\,x \mid x \sim D_{ASR}\,\},
\end{aligned}
}
\label{eq:stage-schedule}
\end{equation}

\noindent where $\alpha$ and $\beta$ are the sampling probabilities for stages 1 and 2.

\section{Experimental setup}

\subsection{Acoustic Model}
We use Whisper~\cite{radford2023robust}, a large-scale multilingual Transformer encoder--decoder model trained on approximately 1 million hours of weakly labeled speech data and an additional 4 million hours of pseudo-labeled audio obtained via self-training.  Its large-scale multilingual pretraining enables strong zero-shot generalization; however, recent evaluations reveal substantial degradation under dialectal mismatch, motivating structured adaptation strategies. In our experiments, we evaluate three model scales: \textit{Whisper-small}, \textit{Whisper-medium}, and \textit{Whisper-large-v3}, to analyze the impact of model capacity on dialect adaptation performance.

\subsection{Dialects}
\begin{figure} [ht]
    \centering
    \includegraphics[width=0.65\linewidth]{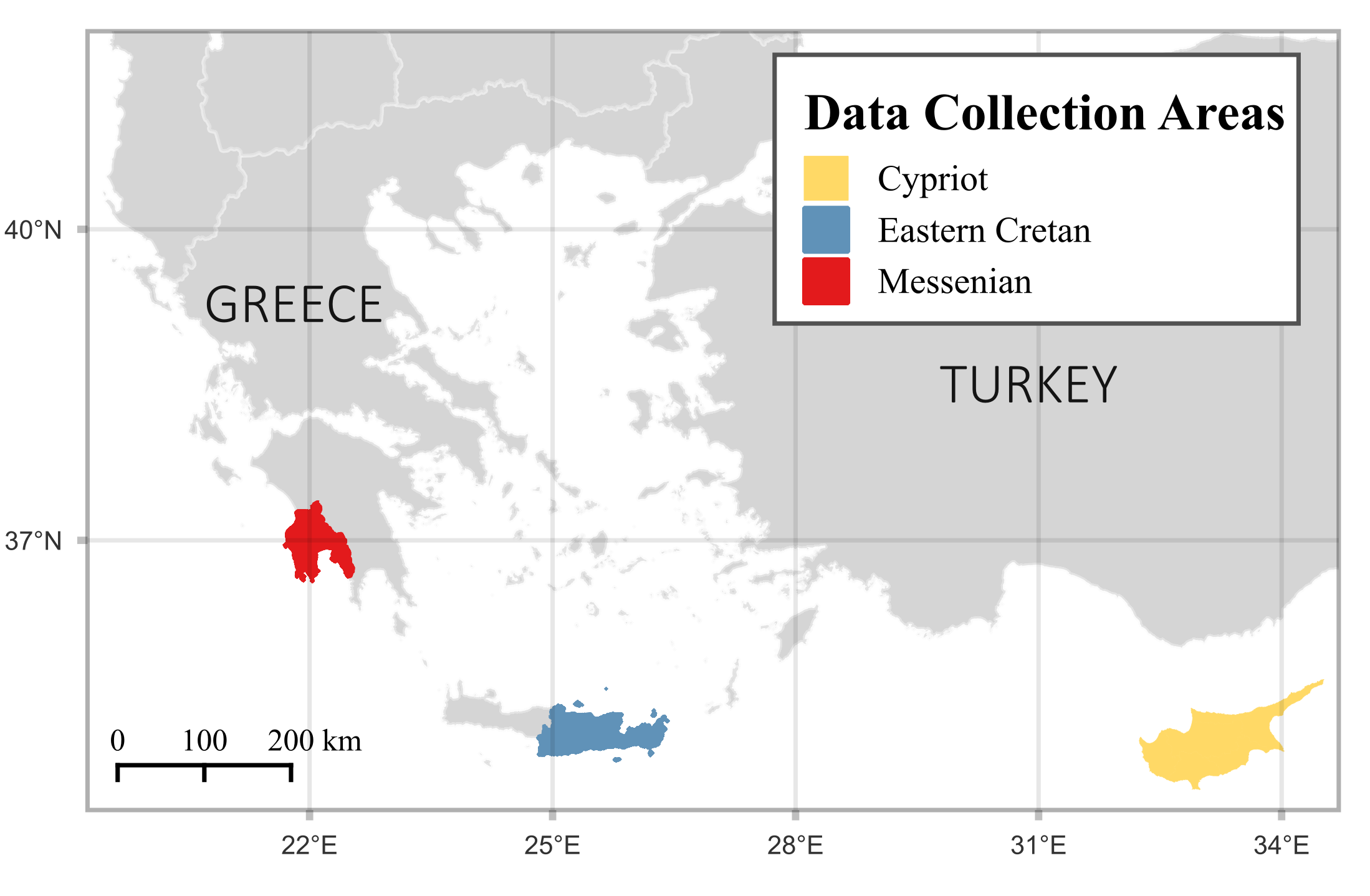}
    \caption{Geographical distribution of the dialectal data examined in this work.}
    \label{fig:map}
    \vspace{-0.5cm}
\end{figure}

We experiment on three Greek dialects—Cypriot, Cretan, and Messenian—all belonging to the southern dialect zone, which also includes SMG, but classified into distinct subgroups \cite{trudgill_modern_2003}. Their distribution in the Eastern Mediterranean is shown in Figure~\ref{fig:map}.

\noindent
\textbf{Cypriot Dialect}: Cypriot Greek (CG) belongs to the South-Eastern Greek dialect group and is spoken by more than 700,000 speakers in Cyprus and diaspora communities (Population Census of Cyprus, 2011). It is considered the most vital non-standard variety of Modern Greek~\cite{ref_cyprus_census}. 
For ASR training, we use version 23.0 of the Mozilla Common Voice Spontaneous Speech dataset for Cypriot Greek (``el-CY''), comprising 1,284 validated clips (approximately 10.9 hours) from 10 speakers, publicly available through the Mozilla Data Collective.\footnote{\scriptsize \url{https://datacollective.mozillafoundation.org/}} 
Audio was further segmented into sentence-level utterances using forced alignment, and segments longer than 30\,s were removed to match Whisper's input constraints. 
As CG lacks a fully standardized orthography, transcripts were produced by native speakers and linguistically homogenized to reduce spelling variation. 
A deterministic Unicode-level normalization pipeline was applied to all transcripts: lowercasing, canonical normalization, punctuation standardization, removal of non-linguistic artefacts, monotonic conversion, and correction of mixed Greek–Latin spellings. Importantly, dialect-specific lexical forms are preserved rather than mapped to SMG, maintaining phonological distinctiveness during training.

\noindent
\textbf{Cretan Dialect}: Cretan Greek is spoken primarily on the island of Crete and remains highly vital in everyday communication~\cite{kontosopoulos2008}. It exhibits distinctive phonological and lexical features shaped by geographical isolation and historical contact. 
We use the corpus introduced by Vakirtzian et al.~\cite{vakirtzian2024}, consisting of archival radio broadcasts (1998–2001) from Radio Mires (Messara region, Heraklion), digitized from the Vikelaia Municipal Library archive. The recordings include folklore narratives representative of the local variety. Initial transcriptions were generated using Whisper Large-v2 and manually corrected in collaboration with members of the local community. The corpus contains 12,921 tokens across 2,589 utterances (2h~1m~35s original duration; 1h~21m~12s after preprocessing).

\noindent
\textbf{Messenian Dialect}: Messenian is spoken in the southwestern Peloponnese and belongs to the broader Peloponnesian dialect group. Although historically related to varieties contributing to SMG~\cite{horrocks2010,kontosopoulos2008}, documented material reveals notable phonological deviations and internal variation~\cite{pantelidis2001accent,pantelidis2001phonetic}. 
We use the Messenian corpus introduced in Vakirtzian et al.~\cite{vakirtzian2024} to ensure comparability with prior dialectal ASR evaluations. The corpus comprises 4,721 tokens across 590 utterances (39m~45s original duration; 37m~42s after preprocessing).

\subsection{Speech-to-Text Translation and Standard Greek Data}

To support speech-to-text translation (ST) supervision within the proposed curriculum framework, all Greek and dialectal transcripts were paired with English translations. English translations were generated using Llama-Krikri-8B-Instruct~\cite{roussis-etal-2025-krikri}. 
All automatically generated translations were subsequently manually reviewed and corrected to ensure semantic adequacy and proper alignment with the corresponding audio segments. All datasets were structured in a unified HuggingFace format consisting of three fields: \texttt{audio} (16 kHz waveform), \texttt{text}, and \texttt{task}. The task field specifies whether the objective is speech transcription or speech-to-text translation, while the text field contains the corresponding target sequence. This unified representation enables flexible sampling across tasks and dialects during staged curriculum training. For high-resource standard-language supervision in the early curriculum stages, we additionally employ the Greek Podcast Corpus (GPC)~\cite{Paraskevopoulos2024TheGP}. GPC consists of 3,124 hours of weakly supervised Greek podcast audio, with transcriptions generated using the WhisperX pipeline~\cite{bain2022whisperX}. In our experiments, we use the GPC-5h subset, comprising 5 hours per category from four thematic domains (True Crime, Business, Comedy, and Education). 




\subsection{Experimental Settings}
\subsubsection{Fine-Tuning Baseline}

As a baseline, we perform conventional supervised fine-tuning (FT) of a pretrained Whisper model~\cite{radford2023robust} separately for each dialect. 
Audio is resampled to 16~kHz and truncated to 30~seconds. Training is performed for a maximum of 2,048 update steps. During inference, greedy decoding is applied with a maximum generation length of 225 tokens. 
To promote stable adaptation, the encoder is frozen while keeping the convolutional feature extractor trainable.

\subsubsection{Staged Multitask Curriculum Training}

For curriculum-based adaptation, we adopt a four-stage bimodal training procedure. 
For Cypriot Greek and Cretan, each stage uses a fixed budget of 8{,}000 samples drawn from task--domain pools (Greek ASR, Greek$\rightarrow$EN translation, Dialect ASR, Dialect$\rightarrow$EN translation). 
For Messenian, due to limited data availability, 2{,}000 samples are used per stage. 
ASR–translation ratios vary across stages according to predefined schedules. Specifically, we consider a progressive shift from 0.4/0.6 to 0.6/0.4, a symmetric 0.5/0.5 configuration maintained across both stages, 
a translation-leaning schedule (0.2/0.8 to 0.4/0.6), 
and an ASR-leaning schedule (0.6/0.4 to 0.8/0.2). Finally, to isolate the role of translation supervision, we construct a three-stage curriculum variant that excludes translation entirely. In this ASR-only setting, training relies exclusively on transcription data while preserving the same staged domain transition from Standard Greek to the target dialect.






Training proceeds sequentially, with each stage initialized from the final checkpoint of the previous one. 
Task-specific decoder prompts are dynamically injected during training based on the task field of each sample, which indicates whether the sample corresponds to transcription or translation. Stage-specific learning rates across stages S0--S3 were set to $5\times10^{-5}$/$3\times10^{-5}$/$2\times10^{-5}$/$5\times10^{-6}$ for Whisper-small, $3\times10^{-5}$/$2\times10^{-5}$/$1.5\times10^{-5}$/$3\times10^{-6}$ for Whisper-medium, and $2\times10^{-5}$/$1.1\times10^{-5}$/$1\times10^{-5}$/$5\times10^{-6}$ for Whisper-large-v3. In the final stage, decoding is constrained to Greek transcription via task-specific prompts. 
For Eq.~\eqref{eq:stage-schedule}, we set $\alpha=0.4$ and $\beta=0.6$. All models are evaluated using Word Error Rate (WER) and Character Error Rate (CER) on held-out dialect-specific test sets.








\begin{table}[t]
\centering
\small
\setlength{\tabcolsep}{7pt}
\resizebox{\columnwidth}{!}{
\begin{tabular}{llcccccc}
\toprule
& & \multicolumn{2}{c}{\textbf{Cypriot}} 
  & \multicolumn{2}{c}{\textbf{Cretan}} 
  & \multicolumn{2}{c}{\textbf{Messenian}} \\
\cmidrule(lr){3-4} \cmidrule(lr){5-6} \cmidrule(lr){7-8}
\textbf{Model} & \textbf{Setting} 
& \textbf{WER} & \textbf{CER} 
& \textbf{WER} & \textbf{CER} 
& \textbf{WER} & \textbf{CER} \\
\midrule

\multirow{3}{*}{\textit{small}}
& ZS  & 81.27 & 49.21 & 93.88 & 65.69 & 67.49 & 46.69 \\
& FT  & 52.38 & 32.33 & 51.37 & 18.75 & 41.97 & 19.74 \\
& Curr. & \textbf{35.61} & \textbf{21.09} 
       & \textbf{29.51} & \textbf{8.53} 
       & \textbf{30.25} & \textbf{12.94} \\
\midrule

\multirow{3}{*}{\textit{medium}}
& ZS  & 69.03 & 39.69 & 77.98 & 55.98 & 61.44 & 57.38 \\
& FT  & 37.85 & 26.71 & 41.07 & 15.06 & 22.31 & 9.25 \\
& Curr. & \textbf{32.47} & \textbf{20.50} 
       & \textbf{21.17} & \textbf{5.88} 
       & \textbf{20.42} & \textbf{7.80} \\
\midrule

\multirow{3}{*}{\textit{large-v3}}
& ZS  & 58.33 & 31.42 & 60.46 & 37.08 & 22.31 & 15.42 \\
& FT  & 33.93 & 21.15 & 33.93 & 12.14 & 15.31 & 6.87 \\
& Curr. & \textbf{24.89} & \textbf{15.39} 
       & \textbf{17.69} & \textbf{5.04} 
       & \textbf{14.56} & \textbf{5.66} \\
\bottomrule
\end{tabular}
}
\caption{Word Error rate (WER) and Character Error Rate (CER) of the proposed method across Greek dialects. ZS: Zero-Shot - no fine-tuning, FT: Fine-tuned, Curr.: Proposed multi-stage curriculum.}
\label{tab:dialect_results}
\vspace{-0.5cm}

\end{table}







\begin{table}[t]
\centering
\small
\setlength{\tabcolsep}{9pt}
\resizebox{0.7\columnwidth}{!}{

\begin{tabular}{l c c c c}
\toprule
\textbf{Model} & $\mathbf{\alpha}$ & $\mathbf{\beta}$  & \textbf{WER} & \textbf{CER} \\
\midrule

\multirow{4}{*}{\textit{small}} 
& 0.4 & 0.6  & 35.61 & 21.09 \\
& 0.5 & 0.5  & \textbf{33.56} & \textbf{18.93} \\
& 0.2 & 0.4  & 36.63 & 21.31 \\
& 0.6 & 0.8 & 40.22 & 24.13 \\
\midrule

\multirow{4}{*}{\textit{medium}} 
& 0.4 & 0.6 & 32.47 & 20.50 \\
& 0.5 & 0.5  & 30.63 & 19.66 \\
& 0.2 & 0.4 & 31.16 & \textbf{19.14} \\
& 0.6 & 0.8 & \textbf{30.26} & 19.32 \\
\midrule

\multirow{4}{*}{\textit{large-v3}} 
& 0.4 & 0.6 & \textbf{24.89} & \textbf{15.39} \\
& 0.5 & 0.5 & 25.28 & 15.49 \\
& 0.2 & 0.4 & 27.30 & 17.51 \\
& 0.6 & 0.8 & 27.10 & 17.14 \\
\bottomrule
\end{tabular}
}
\caption{Effect of curriculum ratio design on Cypriot Greek ASR performance.}
\label{tab:curriculum_ratio_comparison}
\vspace{-1cm}

\end{table}

\section{Results}

Table~\ref{tab:dialect_results} reports WER and CER across dialects under zero-shot, standard fine-tuning (FT), and curriculum training. Curriculum consistently outperforms both baselines across all dialects and model sizes, with particularly large gains for smaller models. For Cypriot (8K), the \textit{small} model improves from 81.27\% WER (zero-shot) to 35.61\% with curriculum, while \textit{large-v3} reaches 24.89\%. Similar reductions are observed for Cretan, and in the low-resource Messenian setting (2K), curriculum remains effective (e.g., 67.49\% → 30.25\% for \textit{small}), indicating robustness under limited supervision.

\noindent\textbf{The effect of different curriculum schedules:} 
Table~\ref{tab:curriculum_ratio_comparison} examines different supervision schedules on Cypriot Greek. All variants share a translation-only initialization stage, followed by two stages and final dialect ASR specialization. For the \textit{small} model, a balanced 50/50 strategy performs best (33.56 WER), outperforming translation-heavy and ASR-heavy variants. The \textit{medium} model shows limited sensitivity to ratio selection, while \textit{large-v3} performs best under the original gradual-shift schedule. These results show that, while the tuning of the curriculum schedule is model-dependent, a balanced curriculum offers a good starting point for all Whisper variants.

\noindent\textbf{The effect of including donor language data:} 
In Table~\ref{tab:gpc_ablation} we evaluate the effect of including Greek pre-alignment data (GPC). For Cypriot and Cretan, differences are minor, indicating that curriculum adaptation remains stable in higher-resource settings. However, in low-resource Messenian, performance degrades more noticeably without GPC, especially for \textit{small} and \textit{large-v3}. 

\noindent\textbf{The effect of multi-tasking with ASR and ST:} 
Table \ref{tab:all_dialects_with_without} presents the comparison across dialects and model scales with and without the joint translation task. For this, we construct a curriculum variant without translation supervision, in which training relies exclusively on ASR data while following the same staged domain transition from Standard Greek to the target dialect. For each dialect (Cypriot, Cretan, and Messenian), the ASR-only curriculum is defined as follows: Stage 0 consists of 100\% Standard Greek ASR, Stage 1 mixes 50\% Standard Greek ASR and 50\% Dialect ASR, and Stage 2 consists of 100\% Dialect ASR. This variant isolates the effect of domain scheduling in the absence of cross-lingual supervision, enabling a direct comparison with the proposed diagonal curriculum that incorporates translation.  Incorporating translation consistently yields lower WER and CER in all evaluated settings. The improvements are most pronounced for the Small model, where gains exceed 12 absolute WER points, while Medium and Large-v3 models also exhibit systematic benefits. Overall, the results indicate that translation supervision provides additional stabilization during domain transition, beyond what can be achieved through ASR-only curriculum scheduling.

\begin{table}[t]
\centering
\small
\resizebox{\columnwidth}{!}{
\begin{tabular}{lccccccc}
\toprule
& & \multicolumn{2}{c}{\textbf{Cypriot}} 
  & \multicolumn{2}{c}{\textbf{Cretan}} 
  & \multicolumn{2}{c}{\textbf{Messenian}} \\
\cmidrule(lr){3-4} \cmidrule(lr){5-6} \cmidrule(lr){7-8}
\textbf{Model} & \textbf{Donor Language} 
& \textbf{WER} & \textbf{CER} 
& \textbf{WER} & \textbf{CER} 
& \textbf{WER} & \textbf{CER} \\
\midrule

\multirow{2}{*}{\textit{small}}
& w/o
& \textbf{35.01} & \textbf{20.28} 
& \textbf{29.00} & \textbf{8.49} 
& 32.14 & 13.08 \\
& w/
& 35.61 & 21.09 
& 29.51 & 8.53 
& \textbf{30.25} & \textbf{12.94} \\

\midrule

\multirow{2}{*}{\textit{medium}}
& w/o 
& \textbf{31.02} & \textbf{19.93} 
& 23.47 & 6.53 
& 20.60 & 8.42 \\
& w/
& 32.47 & 20.50 
& \textbf{21.17} & \textbf{5.88} 
& \textbf{20.42} & \textbf{7.80} \\

\midrule

\multirow{2}{*}{\textit{large-v3}}
& w/o 
& 25.98 & 16.81 
& 17.69 & 5.04 
& 17.20 & 6.90 \\
& w/
& \textbf{24.89} & \textbf{15.39} 
& \textbf{17.69} & \textbf{5.04} 
& \textbf{14.56} & \textbf{5.66} \\

\bottomrule
\end{tabular}
}
\caption{Comparison of curriculum training with and without donor data from Standard Modern Greek (GPC).}
\label{tab:gpc_ablation}
\vspace{-0.5cm}

\end{table}

\begin{table}[t]
\centering

\resizebox{\columnwidth}{!}{
\begin{tabular}{lccccccc}
\toprule
 &  & \multicolumn{2}{c}{\textbf{Cypriot}} 
 & \multicolumn{2}{c}{\textbf{Cretan}} 
 & \multicolumn{2}{c}{\textbf{Messenian}} \\
\cmidrule(lr){3-4} \cmidrule(lr){5-6} \cmidrule(lr){7-8}
\textbf{Model} & \textbf{Translation} & \textbf{WER} & \textbf{CER} & \textbf{WER} & \textbf{CER} & \textbf{WER} & \textbf{CER} \\
\midrule

\multirow{2}{*}{\textit{Small}}
& w/o  & 47.84 & 36.59 & 44.64 & 27.80 & 44.05 & 29.23 \\
& w/  & \textbf{35.61} & \textbf{21.09} & \textbf{29.51} & \textbf{8.53} & \textbf{30.25} & \textbf{12.94} \\
\midrule

\multirow{2}{*}{\textit{Medium}}
& w/o 
& 35.45 & 21.93
& 24.23 & 7.18
& 23.44 & 10.77 \\
& w/ 
& \textbf{32.47} & \textbf{20.50}
& \textbf{21.17} & \textbf{5.88}
& \textbf{20.42} & \textbf{7.80} \\
\midrule

\multirow{2}{*}{\textit{Large-v3}}
& w/o 
& 30.01 & 19.44
& 24.57 & 7.29
& 17.58 & 7.90 \\
& w/ 
& \textbf{24.89} & \textbf{15.39}
& \textbf{17.69} & \textbf{5.04}
& \textbf{14.56} & \textbf{5.66} \\
\bottomrule

\end{tabular}
}
\caption{Comparison of curriculum training with and without translation across dialects. }
\label{tab:all_dialects_with_without}
\vspace{-1cm}

\end{table}

\section{Conclusions \& Future Work}

We introduced a staged multitask curriculum for low-resource dialectal ASR, progressively transitioning from standard-language speech translation to dialect-specific transcription. By structuring adaptation across both task and domain dimensions, the proposed framework reduces distributional mismatch and stabilizes training under limited supervision. Across three Greek dialects and multiple Whisper model scales, curriculum-based training consistently outperformed conventional fine-tuning, with particularly strong gains under severe domain shift. Future work will explore the role of linguistic proximity in structured dialect adaptation, examining whether curriculum gains correlate with phonological or orthographic distance across varieties. 
We also plan to investigate parameter-efficient adaptation strategies and phonology-aware regularization to further enhance robustness under low-resource conditions. Finally, we plan to extend our work to more challenging dialectal settings, including Northern Greek varieties and contact-influenced varieties shaped by Turkish and Italo-Romance.

\section{Acknowledgements}

This work received partial funding from the European High-Performance Computing Joint Undertaking (JU) under Grant Agreement No. 101234269 for the Pharos AI Factory project, as well as from the Greek Ministry of Digital Governance and Artificial Intelligence. We also acknowledge the EuroHPC JU for awarding this project access to LEONARDO at CINECA, Italy through a EuroHPC Development Access call (project EUHPC\_D19\_095).

\section{Generative AI Use Disclosure}

Generative AI tools were used solely for language refinement and improving the clarity of the manuscript. All scientific content, experimental design, implementation, analyses, and conclusions were developed, verified, and approved by the authors.

\bibliographystyle{IEEEtran}
\bibliography{mybib}

@inproceedings{vakirtzian2024,
  title={Speech Recognition for Greek Dialects: A Challenging Benchmark},
  author={Vakirtzian, Socrates and Tsoukala, Chara and Bompolas, Stavros and Mouzou, Katerina and Stamou, Vivian and Paraskevopoulos, Georgios and Dimakis, Antonios and Markantonatou, Stella and Ralli, Angela and Anastasopoulos, Antonios},
  booktitle={Proc. Interspeech 2024},
  pages={3974--3978},
  year={2024},
  doi={10.21437/Interspeech.2024-2443}
}

@article{dhasmana2026dialect,
  title={Dialect Matters: Cross-Lingual ASR Transfer for Low-Resource Indic Language Varieties},
  author={Akriti Dhasmana and Aarohi Srivastava and David Chiang},
  journal={ArXiv},
  year={2026},
  volume={abs/2601.04373},
}

@inproceedings{torgbi-etal-2025-adapting,
    title = "Adapting Whisper for Regional Dialects: Enhancing Public Services for Vulnerable Populations in the {U}nited {K}ingdom",
    author = "Torgbi, Melissa  and
      Clayman, Andrew  and
      Speight, Jordan J.  and
      Tayyar Madabushi, Harish",
    editor = "Scherrer, Yves  and
      Jauhiainen, Tommi  and
      Ljube{\v{s}}i{\'c}, Nikola  and
      Nakov, Preslav  and
      Tiedemann, Jorg  and
      Zampieri, Marcos",
    booktitle = "Proceedings of the 12th Workshop on NLP for Similar Languages, Varieties and Dialects",
    month = jan,
    year = "2025",
    address = "Abu Dhabi, UAE",
    publisher = "Association for Computational Linguistics",
    pages = "29--38"
}

@misc{mansour2026doing,
      title={Doing More with Less: Data Augmentation for Sudanese Dialect Automatic Speech Recognition}, 
      author={Ayman Mansour},
      year={2026},
      eprint={2601.06802},
      archivePrefix={arXiv},
      primaryClass={cs.CL},
      url={https://arxiv.org/abs/2601.06802}
}

@inproceedings{tsoukala-et-2026, 
    title = "Extending ASR Evaluation Resources for Modern Greek Dialects",
    author = "Tsoukala, Chara and Bompolas, Stavros and Margariti, Antigoni and Panagiotou, Konstantina and Plaiti, Maria Elisavet and Tzanakaki, Nefeli and Karatsareas, Petros and Ralli, Angela and Anastasopoulos, Antonios and Markantonatou, Stella", 
    booktitle = "Proceedings of the 13th Workshop on NLP for Similar Languages, Varieties and Dialects", 
    year = "2026", 
    address = "Rabat, Morocco", 
    publisher = "Association for Computational Linguistics"
}

@article{trudgill_modern_2003,
  title = {Modern {Greek} dialects: {A} preliminary classification},
  author = {Trudgill, Peter},
  journal = {Journal of Greek Linguistics},
  volume = {4},
  number = {1},
  pages = {45--63},
  year = {2003},
  doi = {10.1075/jgl.4.04tru}
}

@article{singh2023model,
  title={Model Adaptation for ASR in low-resource Indian Languages},
  author={Singh, Abhayjeet and Mehta, Arjun Singh and Khuraishi K S, Ashish and Deekshitha G and Date, Gauri and Nanavati, Jai and Bandekar, Jesuraja and Basumatary, Karnalius and Karthika P and Badiger, Sandhya and Udupa, Sathvik and Kumar, Saurabh and Savitha and Ghosh, Prasanta Kumar and Prashanthi V and Pai, Priyanka and Nanavati, Raoul and Saxena, Rohan and Mora, Sai Praneeth Reddy and Raghavan, Srinivasa},
  journal={arXiv preprint arXiv:2307.07948},
  year={2023},
}

@article{caruana1997multitask,
  title={Multitask Learning},
  author={Rich Caruana},
  journal={Machine Learning},
  year={1997},
  volume={28},
  pages={41-75},
}

@inproceedings{yadavalli22_interspeech,
  title={Multi-Task End-to-End Model for Telugu Dialect and Speech Recognition},
  author={Aditya Yadavalli and Ganesh S Mirishkar and Anil Kumar Vuppala},
  booktitle={Interspeech},
  year={2022},
}

@article{imaizumi2022multidialect,
  title={End-to-end Japanese Multi-dialect Speech Recognition and Dialect Identification with Multi-task Learning},
  author={Ryo Imaizumi and Ryo Masumura and Sayaka Shiota and Hitoshi Kiya},
  journal={APSIPA Transactions on Signal and Information Processing},
  year={2022},
}

@inproceedings{Bengio2009CurriculumL,
  title={Curriculum learning},
  author={Yoshua Bengio and J{\'e}r{\^o}me Louradour and Ronan Collobert and Jason Weston},
  booktitle={International Conference on Machine Learning},
  year={2009},
}

@article{Kuznetsova2022CurriculumOF,
  title={Curriculum Optimization for Low-Resource Speech Recognition},
  author={Anastasia Kuznetsova and Anurag Kumar and Jennifer Drexler Fox and Francis M. Tyers},
  journal={ICASSP 2022 - 2022 IEEE International Conference on Acoustics, Speech and Signal Processing (ICASSP)},
  year={2022},
  pages={8187-8191},
}

@article{xiao2026adapting,
  title={Adapting Where It Matters: Depth-Aware Adaptation for Efficient Multilingual Speech Recognition in Low-Resource Languages},
  author={Xiao, Yang and Holden, Eun-Jung and Dang, Ting},
  journal={arXiv preprint arXiv:2602.01008},
  year={2026},
}

@article{bain2022whisperX,
  title={WhisperX: Time-Accurate Speech Transcription of Long-Form Audio},
  author={Bain, Max and Huh, Jaesung and Han, Tengda and Zisserman, Andrew},
  journal={INTERSPEECH 2023},
  year={2023}
}

@article{10.1109/TASLP.2023.3328280,
author = {Paraskevopoulos, Georgios and Kouzelis, Theodoros and Rouvalis, Georgios and Katsamanis, Athanasios and Katsouros, Vassilis and Potamianos, Alexandros},
title = {Sample-Efficient Unsupervised Domain Adaptation of Speech Recognition Systems: A Case Study for Modern Greek},
year = {2023},
issue_date = {2024},
publisher = {IEEE Press},
volume = {32},
issn = {2329-9290},
doi = {10.1109/TASLP.2023.3328280},
journal = {IEEE/ACM Trans. Audio, Speech and Lang. Proc.},
month = oct,
pages = {286–299},
numpages = {14}
}

@article{Damianos2025MSDACP,
  title={MSDA: Combining Pseudo-labeling and Self-Supervision for Unsupervised Domain Adaptation in ASR},
  author={Dimitrios Damianos and Georgios Paraskevopoulos and Alexandros Potamianos},
  journal={ArXiv},
  year={2025},
  volume={abs/2505.24656},
}

@article{liu2024exploration,
  title={Exploration of Whisper fine-tuning strategies for low-resource ASR},
  author={Liu, Yunpeng and Yang, Xukui and Qu, Dan},
  journal={EURASIP Journal on Audio, Speech, and Music Processing},
  volume={2024},
  number={29},
  pages={1--21},
  year={2024},
  publisher={Springer},
  doi={10.1186/s13636-024-00375-7},
}

@inproceedings{biswas2025whisper,
  author       = {Biswas, Astik and Shevelev, Oleg and Abdaoui, Amine and Tyagi, Vivek and Boumadane, Abdelmoumene},
  title        = {Adapting Whisper for Low-Resource Hindi-English Code-Mix Speech with On-the-Fly Augmentation and LLM-Synthesised Data},
  booktitle    = {Proceedings of Interspeech 2025},
  year         = {2025},
  pages        = {4293--4297},
  doi          = {10.21437/Interspeech.2025-447},
  organization = {ISCA}
}

@article{zhou2025u2whisper,
  title={Adapting Whisper for Streaming Speech Recognition via Two-Pass Decoding},
  author={Hao Zhou and Xingchen Song and Brendan Fahy and Qi Song and Binbin Zhang and Zhendong Peng and Anshul Wadhawan and Denglin Jiang and Apurv Verma and Vinay N Ramesh and Srivas Prasad and Michele M. Franceschini},
  journal={ArXiv},
  year={2025},
  volume={abs/2506.12154},
}

@inproceedings{radford2023robust,
  title={Robust Speech Recognition via Large-Scale Weak Supervision},
  author={Alec Radford and Jong Wook Kim and Tao Xu and Greg Brockman and Christine McLeavey and Ilya Sutskever},
  booktitle={International Conference on Machine Learning},
  year={2022},
}

@misc{ref_cyprus_census,
  author = {{Statistical Service of Cyprus}},
  title = {Population Census 2011: Population by Language},
  year = {2011},
  address = {Nicosia, Cyprus}
}

@book{kontosopoulos2008,
  author = {Kontosopoulos, Nikolaos},
  title = {Dialects and Idioms of Modern Greek},
  edition = {5},
  publisher = {Grigoris},
  address = {Athens},
  year = {2008}
}

@book{horrocks2010,
  author = {Horrocks, Geoffrey C.},
  title = {Greek: A History of the Language and its Speakers},
  edition = {2},
  publisher = {Wiley-Blackwell},
  year = {2010}
}

@inproceedings{pantelidis2001accent,
  author = {Pantelidis, Nikolaos},
  title = {Peloponnesian dialectal accent and Standard Modern Greek},
  booktitle = {Proceedings of the Fourth International Conference of Greek Linguistics},
  year = {2001},
  pages = {480--486}
}

@article{pantelidis2001phonetic,
  author = {Pantelidis, Nikolaos},
  title = {Phonetic observations in a Messenian dialect},
  journal = {Studies in Greek Linguistics},
  pages = {550--561},
  year = {2001}
}

@inproceedings{roussis-etal-2025-krikri,
    title = "Krikri: Advancing Open Large Language Models for {G}reek",
    author = "Roussis, Dimitris  and
      Voukoutis, Leon  and
      Paraskevopoulos, Georgios  and
      Sofianopoulos, Sokratis  and
      Prokopidis, Prokopis  and
      Papavassileiou, Vassilis  and
      Katsamanis, Athanasios  and
      Piperidis, Stelios  and
      Katsouros, Vassilis",
    editor = "Christodoulopoulos, Christos  and
      Chakraborty, Tanmoy  and
      Rose, Carolyn  and
      Peng, Violet",
    booktitle = "Findings of the Association for Computational Linguistics: EMNLP 2025",
    month = nov,
    year = "2025",
    address = "Suzhou, China",
    publisher = "Association for Computational Linguistics",
    doi = "10.18653/v1/2025.findings-emnlp.268",
    pages = "5012--5033",
    ISBN = "979-8-89176-335-7"
}

@article{Paraskevopoulos2024TheGP,
  title={The Greek podcast corpus: Competitive speech models for low-resourced languages with weakly supervised data},
  author={Georgios Paraskevopoulos and Chara Tsoukala and Athanasios Katsamanis and Vassilis Katsouros},
  journal={ArXiv},
  year={2024},
  volume={abs/2406.15284},
}

\end{document}